\documentclass[conference]{IEEEtran}
\IEEEoverridecommandlockouts
\usepackage{cite}
\usepackage{amsmath,amssymb,amsfonts}
\usepackage{algorithmic}
\usepackage{graphicx}
\usepackage{textcomp}
\usepackage{xcolor}
\usepackage{float}
\usepackage{makecell}
\def\BibTeX{{\rm B\kern-.05em{\sc i\kern-.025em b}\kern-.08em
    T\kern-.1667em\lower.7ex\hbox{E}\kern-.125emX}}
\begin{document}

\title{Gaze as Images: Evaluating Frozen Vision-Language Encoders for Distinguishing Autism Subgroups by IQ}

\author{
\IEEEauthorblockN{Targol Bakhtiarvand\IEEEauthorrefmark{1},
Jugal Kalita\IEEEauthorrefmark{1},
Pamela Ventola\IEEEauthorrefmark{2},
Frederick Shic\IEEEauthorrefmark{3}\IEEEauthorrefmark{4},
Adham Atyabi\IEEEauthorrefmark{1}}
\IEEEauthorblockA{\IEEEauthorrefmark{1}University of Colorado Colorado Springs, Colorado Springs, CO, USA}
\IEEEauthorblockA{\IEEEauthorrefmark{2}Yale University, New Haven, CT, USA}
\IEEEauthorblockA{\IEEEauthorrefmark{3}Seattle Children's Research Institute, Seattle, WA, USA}
\IEEEauthorblockA{\IEEEauthorrefmark{4}University of Washington School of Medicine, Seattle, WA, USA\\
Email: \{tbakhtia, jkalita, aatyabi\}@uccs.edu}
}
\maketitle
\begin{abstract}
Eye-tracking classifiers for autism are mostly trained on small datasets and can rely on recording site, age, and data quality rather than gaze. We ask whether frozen, language-aligned image encoders can represent rendered gaze across groups that differ in intellectual functioning, under an evaluation that exposes these shortcuts. Each trial's gaze was rendered as a heatmap and embedded with frozen encoders (Qwen2.5-VL-7B, CLIP ViT-L/14, DINOv2, ResNet-50); a linear probe separated typically developing children (TD, $n=65$), autistic children with FSIQ $\geq 85$ (ASD-HI, $n=33$), and autistic children with FSIQ $< 85$ (ASD-LI, $n=33$) from two main sites. Under child-level repeated cross-validation, language-aligned encoders reached three-class balanced accuracies of 0.60 (Qwen2.5-VL; 0.58 with the layer selected inside each training fold) and 0.62 (CLIP, exploratory) against a chance level of 0.33, compared with 0.49 for age and data quality, 0.51 for 46 classical gaze statistics, and 0.55 for a baseline model that includes site; these gains were not significant with 131 children, and the macro-averaged area under the ROC curve (AUROC) did not separate the encoders from the site shortcut, although adding the embedding to it raised AUROC from 0.76 to 0.81. The signal was strongest for dynamic biological motion and for ASD-HI versus ASD-LI (0.68), partly reflected the amount of recorded gaze, tracked full-scale IQ within the autistic group ($\rho = -0.53$), and did not transfer to a held-out site for the three-class problem. Attributions passed a deletion test, and dwell on the most-viewed regions was graded TD $>$ ASD-HI $>$ ASD-LI. Frozen image encoders are a promising, inexpensive representation of gaze, a 7B vision-language model appears unnecessary, and naive baselines should be reported routinely in multi-site gaze classification.
\end{abstract}

\section{Introduction}
Autistic children differ widely, and intellectual functioning is a major source of this variability rather than a secondary detail~\cite{Wolff2022Autism}. A binary typically developing (TD) versus autism spectrum disorder (ASD) label therefore hides structure, and computational studies increasingly model variation within ASD, including cognitive profiles~\cite{Li2024Individual}.

Eye-tracking records where and when a viewer looks, giving a dense behavioral signal that can be collected in brief viewing paradigms~\cite{Ghazal2026Development,jones2023eye }. Eye-tracking studies report group differences in social attention, including less looking at faces, eyes, and biological motion~\cite{Vinçon-Leite2026Global, frazier2021social}. Computational approaches mostly summarize gaze with hand-crafted measures such as dwell time and fixation statistics, or train convolutional and recurrent networks on small datasets; others fine-tune ImageNet-pretrained CNNs on scanpath images~\cite{elbattah2022vision, duan2019dataset, jiang2017learning, wang2015atypical}.

Two issues arise when using these methods. Limited eye-tracking data causes models trained on specific tasks to overfit. Sample sizes, data used, and validation methods also vary, leading to inconsistent accuracy scores~\cite{Wolfers2019From}. If samples from the same child appear in both the training and test sets, this can inflate accuracy. Similarly, if a site is associated with each group, the model may learn the site rather than the person. Large pretrained vision-language models offer general-purpose visual representations, but most autism-related VLM work uses facial images or video~\cite{Elasri2026Explainable}. Prior gaze-based VLM work, BioMotion-VL~\cite{petrov2026biomotionvl}, combined scanpath images with statistical captions for binary TD versus ASD classification within a single biological-motion paradigm. It is unknown whether a frozen pretrained VLM can represent rendered gaze across groups that differ in intellectual functioning, and whether that representation holds up when shortcuts are controlled.
We address both problems. We render each gaze trial as a heatmap, extract frozen embeddings from Qwen2.5-VL-7B~\cite{Bai2025Qwen2.5-VL}, and train a lightweight classifier to distinguish TD children, autistic children with full-scale IQ $\geq 85$ (ASD-HI), and autistic children with full-scale IQ $< 85$ (ASD-LI). All analyses use child-level splits, complemented by leave-one-subject-out and leave-one-site-out testing, and we compare against explicit naive baselines built from site, age, and data quality (valid-sample fraction). We also control for gaze density, compare stimulus paradigms, test whether the model’s attributions are faithful, and compare the VLM with other frozen image encoders. Our contributions are:
\begin{itemize}
  \item A shortcut-aware evaluation for multi-site gaze classification (child-level cross-validation, leave-one-subject-out, leave-one-site-out, explicit shortcut and density controls) and the finding that site, age, and data quality alone reach 0.55 three-class balanced accuracy.
  \item To our knowledge, the first gaze-based three-class TD / ASD-HI / ASD-LI classification, and an exploratory comparison of frozen image encoders on rendered gaze, in which language-aligned encoders (CLIP, Qwen2.5-VL) scored higher than ImageNet-supervised and self-supervised ones and CLIP matched the 7B VLM at a fraction of the cost.
  \item Evidence on where the signal lives: dynamic biological motion, gaze concentration graded by group and by full-scale IQ within the autistic group, partial dependence on gaze density, and no three-class transfer to a new site.
\end{itemize}
\begin{figure*}[t]
\centering
\includegraphics[width=\textwidth,height=0.23\textheight,keepaspectratio]{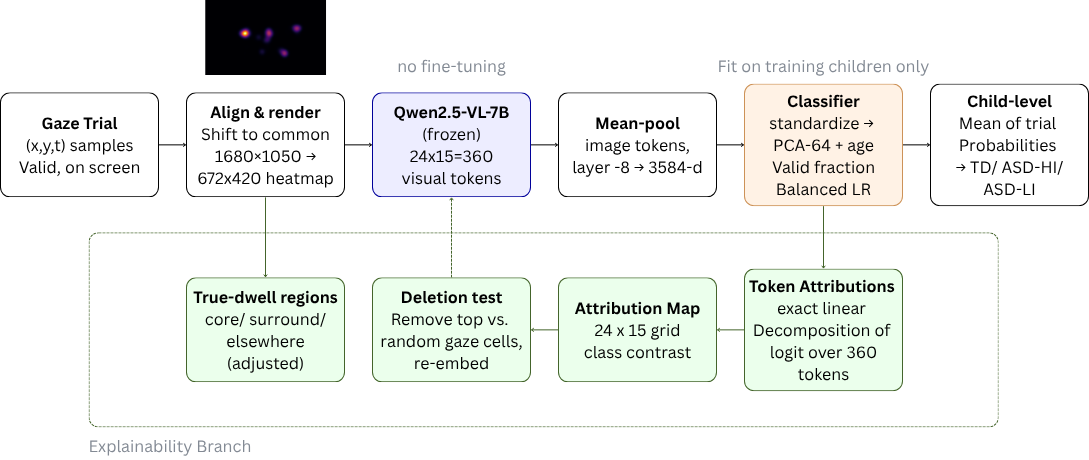}
\caption{Pipeline from gaze trial to child-level prediction. Each gaze trial is aligned to a common frame and rendered as a heatmap, embedded with a frozen Qwen2.5-VL-7B, and classified by a lightweight head fit on training children only; trial probabilities are averaged per child. The explainability branch decomposes the logit over the visual tokens, validates the attribution with a deletion test, and relates it to true dwell on the most-viewed regions.}
\label{fig:pipeline}
\end{figure*}
\section{Methods}
\subsection{Dataset}
A total of 141 children from three sites (A, B, and C) participated. Autistic participants were assigned to two groups by full-scale IQ (FSIQ), giving three groups in total: typically developing (TD), autistic children with FSIQ $\geq 85$ (ASD-HI), and autistic children with FSIQ $< 85$ (ASD-LI). We excluded nine autistic children without an FSIQ score, because they could not be assigned to ASD-HI or ASD-LI, and one child with no usable gaze data, leaving 131 children (Table~\ref{tab:participants}). TD children were on average younger than both autistic groups (7.2 vs.\ 9.2 and 9.9 years), and nine TD children were younger than 3 years; we therefore include age as a covariate and as a naive baseline in all analyses and report a sensitivity analysis restricted to children aged 3 years or older. Group composition differed strongly between sites (34\% autistic children at site A vs.\ 70\% at site B), so site is confounded with group through recruitment. Children watched short movies from four stimulus paradigms: dynamic biological motion (db), animate mechanical motion (am), social referencing (sr), and theory of mind (tm). Thirteen movies from the db, am, and sr paradigms were shown at every site; the remaining movies varied by site, and theory-of-mind movies were shown only at sites B and C (61 children). Each child contributed 19--38 trials (median 21), for 2,972 trials in total, 1,711 of them on the 13 shared movies.

\begin{table}[t]
\centering
\caption{Participants after exclusions: number per site (A/B/C), age in years (mean, range), boys, full-scale IQ (mean $\pm$ SD, range), and valid-sample fraction (mean $\pm$ SD).}
\label{tab:participants}
\footnotesize
\setlength{\tabcolsep}{3pt}
\begin{tabular}{lcccccc}
\hline
Group & $n$ & A/B/C & Age & Boys & FSIQ & Valid \\
\hline
TD     & 65 & 46/18/1 & \makecell{7.2\\(0.3--17.9)} & 35 & \makecell{115.2 $\pm$ 15.1\\(73--153)$^{a}$} & \makecell{0.958\\$\pm$ 0.034} \\
ASD-HI & 33 & 11/22/0 & \makecell{9.2\\(3.4--18.3)} & 24 & \makecell{97.9 $\pm$ 8.6\\(85--121)}         & \makecell{0.930\\$\pm$ 0.060} \\
ASD-LI & 33 & 13/20/0 & \makecell{9.9\\(3.5--20.6)} & 25 & \makecell{58.4 $\pm$ 16.4\\(20--83)}         & \makecell{0.852\\$\pm$ 0.118} \\
\hline
\multicolumn{7}{l}{\scriptsize $^{a}$\,$n=61$; four TD children have no FSIQ score.}
\end{tabular}
\end{table}

All analyses use the 13 movies shown at every site (1,711 trials) unless stated otherwise. Gaze was recorded with an SR Research EyeLink 1000 Plus in binocular remote mode at 500~Hz; the gaze files available for this analysis have an effective sampling rate of approximately 60~Hz, and all timing-based thresholds below refer to that rate. Autism diagnoses were confirmed by clinical assessment, and full-scale IQ was measured with the Stanford--Binet abbreviated battery, supplemented by the DAS-II General Conceptual Ability score; TD children were not assigned by FSIQ, and four have no score. Procedures were approved by the institutional review board, and guardians provided informed consent. Participants ranged from infancy to 20 years. We refer to them as children for brevity.

\subsection{Gaze Rendering}
We kept only samples that the eye tracker marked as valid and that fell on screen, and dropped trials with fewer than 30 valid samples (0.5~s). The valid-sample fraction of a trial is the number of valid samples divided by the total number of samples. Site A used a $1920{\times}1200$ display and sites B and C a $1680{\times}1050$ display, with movies shown at the same pixel size in the center of the screen; we therefore shifted all gaze into a common, centered $1680{\times}1050$ frame and discarded samples outside it. On movies shown at both display types, gaze positions from the two setups agreed after alignment (regression slope 0.99). Each trial was rendered as a $672{\times}420$ heatmap: gaze samples were accumulated on the canvas, smoothed with a Gaussian ($\sigma = 12$ pixels, about 34 screen pixels), normalized to a maximum of 1, and color-mapped with the \emph{inferno} colormap on a black background. For the density control, each trial was also rendered as a scanpath image (gaze trace colored by time) from only its first 300 valid samples (5~s), excluding shorter trials, so that every image is drawn from the same amount of gaze and the classifier cannot rely on how much gaze was recorded.
\subsection{VLM Embeddings}
We used Qwen2.5-VL-7B-Instruct in 16-bit floating point (fp16), with its native dynamic-resolution vision encoder and MLP-based vision--language merger left unmodified~\cite{Bai2025Qwen2.5-VL}. The vision encoder splits the image into $14{\times}14$ patches and merges each $2{\times}2$ group into one token, so a $672{\times}420$ image, whose sides are multiples of 28, yields $24{\times}15 = 360$ visual tokens without resizing~\cite{Bai2025Qwen2.5-VL}. The embedding for each trial is the mean of the image-token hidden states at layer $-8$ (3584-d). We also evaluated layers 0, $-16$ and $-1$ (Table~\ref{tab:layers}) and report layer $-8$, which performed best (Section~\ref{sec:results}). For comparison, the same images were also embedded with three other frozen encoders: ImageNet-supervised ResNet-50 (global-average-pooled features), CLIP ViT-L/14~\cite{radford2021learning}, and DINOv2 ViT-B/14~\cite{oquab2023dinov2} (class-token features), after padding each image to a square without cropping and resizing it to $224{\times}224$. We also took Qwen2.5-VL's own vision-encoder output (layer 0, before any language-model layer). Qwen2.5-VL sees the native $672{\times}420$ image, whereas the comparison encoders see the padded $224{\times}224$ version. All embeddings were computed once on a single NVIDIA TITAN RTX GPU (fp16 for Qwen2.5-VL). The classifiers run on cached embeddings.
\subsection{Classifier}
Embeddings were standardized and reduced to 64 dimensions with principal component analysis (PCA), both fitted on the training children only. We appended the standardized age and valid-sample fraction and trained a logistic regression with class-balanced weights. A child's prediction is the class with the highest mean probability over that child's trials. We kept the classifier linear and small because the dataset is small. Linear probes on frozen pretrained features are an established way to evaluate representations\cite{radford2021learning, alain2016understanding}. The logistic regression used L2 regularization with $C = 1$; the regularization strength and the 64 PCA components were fixed in advance and not tuned.
\subsection{Evaluation Protocol}
We evaluated the model using child-level 5-fold cross-validation with 10 repetitions. Ten fold assignments were generated once, before any model was run, and stratified by group and site. We also ran leave-one-subject-out and leave-one-site-out evaluations, holding out site A or site B; site C, which contributed one child, was always kept in training. Balanced accuracy was our evaluation metric, with a chance level of $0.33$ for three classes. Children were assigned to folds so that each fold had similar proportions of each group at each site. Balanced accuracy and macro one-vs-rest AUROC were computed on the same test folds for all models. We compared against naive baselines using recording site, age, valid-sample fraction, mean gaze location, or all of these combined, and against 46 classical gaze statistics, including fixation measures from a dispersion-threshold (I-DT) detector (dispersion $\leq 50$~px, duration $\geq 100$~ms). Three comparisons were designated as primary: (H1) VLM embeddings with age and valid-sample fraction versus age and valid-sample fraction alone; (H2) the same model versus the strongest naive baseline (site, age, and valid-sample fraction); and (H3) density-controlled scanpath embeddings with age and valid-sample fraction versus age and valid-sample fraction on the same trials. We tested them with the Nadeau--Bengio corrected resampled $t$-test~\cite{nadeau1999inference, bouckaert2004evaluating}, using the ratio of test to training children (1:4) in its variance correction, with Holm correction across H1--H3; all other comparisons, including the encoder comparison, are secondary, reported without correction, and should be read as exploratory. We also evaluated every combination of paradigms; to score the best combination without optimistic bias, it was selected on validation folds and tested on held-out folds (nested selection).
\subsection{Explainability}
Because the classifier is linear after mean pooling, each class logit splits exactly over the 360 image tokens, giving a token attribution map on the $24{\times}15$ grid; we use each class's contribution minus its mean over classes, computed on held-out folds. To test whether the map is faithful, a deletion test removed the top-attributed versus randomly chosen gaze-containing cells, re-embedded the image, and compared the drop in the probability of the true class. Separately, we measured children's actual dwell: cells were divided into a core (the 10\% of cells with the most pooled gaze across all children), a surrounding ring, and elsewhere, and we compared the fraction of dwell in each region across groups using linear regression adjusted for valid-sample fraction, age, and site. Fig.~\ref{fig:pipeline} summarizes the pipeline and the explainability branch.

\section{Results}
\label{sec:results}
\subsection{Main Classification}
Frozen Qwen2.5-VL embeddings of rendered gaze heatmaps separated TD, ASD-HI, and ASD-LI above chance and numerically above all baselines under child-level evaluation (Table~\ref{tab:main}). The cross-validated balanced accuracy was $0.599 \pm 0.092$ (95\% CI [0.503, 0.697]), compared with a chance level of 0.33, and leave-one-subject-out evaluation gave 0.625 [0.541, 0.707], consistent with the cross-validated result. The model exceeded age and valid-sample fraction alone by 0.105 (H1; 95\% CI [0.015, 0.195]; $p = 0.023$, Holm-adjusted $p = 0.068$) and the strongest naive baseline, which includes recording site, by 0.050 (H2; 95\% CI [-0.056, 0.156]; $p = 0.35$), and it exceeded 46 classical gaze statistics by 0.085 ($p = 0.076$, secondary). These gains are consistent in direction but do not reach significance after correction under the conservative corrected resampled $t$-test with 131 children. For ASD-HI versus ASD-LI, balanced accuracy was 0.684 [0.556, 0.801], compared with 0.626 for age and valid-sample fraction. Intermediate layers worked best (Table~\ref{tab:layers}). Because layer $-8$ was chosen on the same cross-validation results, we also selected the layer inside each training fold using the validation fold: this gave 0.582 (AUROC 0.760), and the mean over layers was 0.581, so roughly 0.02 of the headline accuracy reflects the layer choice (Table~\ref{tab:robust}). On macro AUROC, a secondary, threshold-free measure, the VLM model (0.760) did not differ from the strongest naive baseline (0.761, $p = 0.96$) or significantly from classical gaze statistics (0.713, $p = 0.10$). Per-class recall shows where errors arise (Table~\ref{tab:confusion}): TD children were recognized best (85\%), ASD-LI next (61\%), and ASD-HI was hardest (42\%), with 36\% of ASD-HI children predicted as TD; TD children were never predicted as ASD-LI. CLIP showed the same pattern (83\%, 39\%, 67\%). Because nine TD children were younger than 3 years whereas the youngest autistic child was 3.4 years, we repeated the analysis on children aged 3 years or older ($n = 122$), where the age ranges overlap. Results were essentially unchanged (balanced accuracy 0.591, LOSO 0.627; age and valid-sample fraction alone 0.489), so the main result is not driven by the youngest TD children.

\begin{table}[t]
\centering
\caption{Three-class results (chance: balanced accuracy 0.33, AUROC 0.50). Zero-shot: prompting Qwen2.5-VL directly; all other models include age and valid-sample fraction. CV: child-level 5-fold $\times$10, mean $\pm$ SD; 95\% CI (brackets) from 1{,}000 child-level bootstrap resamples. LOSO: leave-one-subject-out. LOSite: tested on held-out site A / B (n/a for the site shortcut). AUROC: macro one-vs-rest, CV.}
\label{tab:main}
\footnotesize
\setlength{\tabcolsep}{2pt}
\begin{tabular}{lcccc}
\hline
Model & Bal.\ acc.\ CV & LOSO & \makecell{LOSite\\A/B} & AUROC \\
\hline
Zero-shot & 0.333 & -- & -- & 0.378 \\
Age + valid only & \makecell{0.494 $\pm$ 0.087\\{[}0.409, 0.581{]}} & \makecell{0.494\\{[}0.421, 0.572{]}} & 0.567/0.465 & 0.702 \\
Gaze statistics  & 0.513 $\pm$ 0.078 & -- & 0.599/0.463 & 0.713 \\
Site (shortcut)  & 0.548 $\pm$ 0.093 & -- & n/a & 0.761 \\
\textbf{VLM heatmap} & \makecell{\textbf{0.599} $\pm$ \textbf{0.092}\\\textbf{{[}0.503, 0.697{]}}} & \makecell{\textbf{0.625}\\\textbf{{[}0.541, 0.707{]}}} & 0.593/0.487 & 0.760 \\
\hline
\end{tabular}
\end{table}
\begin{table}[t]
\centering
\caption{Qwen2.5-VL-7B layer used for the embedding (heatmap + age + valid-sample fraction; child-level 5-fold CV $\times$10). Layer 0 is the vision-encoder output before any language-model layer. Zero-shot prompting always predicted one class. Its AUROC below 0.5 reflects an uninformative ranking.}
\label{tab:layers}
\begin{tabular}{lccc}
\hline
Layer & 3-class bal.\ acc. & 3-class AUROC & HI vs LI \\
\hline
$0$ (vision encoder) & 0.562 & 0.736 & 0.643 \\
$-16$ & 0.580 & 0.769 & 0.662 \\
$-8$  & \textbf{0.599} & 0.760 & \textbf{0.684} \\
$-1$ (last) & 0.563 & 0.755 & 0.646 \\
\hline
\end{tabular}
\end{table}
\begin{table}[t]
\centering
\caption{LOSO confusion matrix of the VLM model (rows: true group; row \% = per-class recall).}
\label{tab:confusion}
\begin{tabular}{lccc}
\hline
True $\backslash$ Predicted & TD & ASD-HI & ASD-LI \\
\hline
TD ($n=65$)     & \textbf{55} (85\%) & 10 (15\%) & 0 (0\%) \\
ASD-HI ($n=33$) & 12 (36\%) & \textbf{14} (42\%) & 7 (21\%) \\
ASD-LI ($n=33$) & 10 (30\%) & 3 (9\%) & \textbf{20} (61\%) \\
\hline
\end{tabular}
\end{table}

\begin{table}[t]
\centering
\caption{Robustness checks (child-level 5-fold CV $\times$10). $p$: corrected resampled $t$-test on AUROC vs.\ the matching covariate model, uncorrected.}
\label{tab:robust}
\resizebox{\columnwidth}{!}{%
\begin{tabular}{lccc}
\hline
Model & Bal.\ acc. & AUROC & AUROC $p$ \\
\hline
\multicolumn{4}{l}{\emph{Three-class}} \\
VLM (layer $-8$) + age + valid & 0.599 & 0.760 & -- \\
VLM, layer selected in each training fold & 0.582 & 0.760 & -- \\
Age + valid + sex & 0.502 & 0.701 & -- \\
VLM + age + valid + sex & 0.547 & 0.757 & 0.016 \\
Site + age + valid + sex & 0.522 & 0.758 & -- \\
VLM + site + age + valid + sex (nested) & 0.577 & 0.806 & 0.013 \\
Nonlinear age + valid + sex & 0.522 & 0.709 & -- \\
VLM + nonlinear age + valid + sex & 0.541 & 0.760 & 0.008 \\
Age $\geq$ 3 y: VLM + age + valid & 0.591 & 0.748 & -- \\
Age $\geq$ 3 y: age + valid & 0.489 & 0.670 & -- \\
\multicolumn{4}{l}{\emph{Binary TD vs.\ ASD}} \\
Age + valid & 0.675 & 0.752 & -- \\
Site + age + valid & 0.737 & 0.816 & -- \\
Gaze statistics + age + valid & 0.710 & 0.781 & -- \\
VLM + age + valid & 0.756 & 0.812 & -- \\
CLIP + age + valid (exploratory) & 0.748 & 0.840 & -- \\
\hline
\end{tabular}%
}
\end{table}
\subsection{Comparison with Other Frozen Image Encoders}
To test whether a large VLM is needed, we passed the same heatmaps through other frozen encoders with the identical classifier and folds (Table~\ref{tab:encoders}). CLIP ViT-L/14, whose image encoder is trained jointly with language, performed comparably to Qwen2.5-VL (0.623 vs.\ 0.599 balanced accuracy, $p = 0.50$; AUROC 0.799 vs.\ 0.760, $p = 0.12$). In this exploratory comparison, CLIP exceeded age and valid-sample fraction ($+0.129$, $p = 0.0009$), which would remain significant after correcting for the secondary comparisons, and also exceeded classical gaze statistics ($+0.110$, uncorrected $p = 0.016$); its AUROC was higher than that of ResNet-50 (uncorrected $p = 0.021$) and DINOv2 (uncorrected $p = 0.013$), which reached 0.574 and 0.557 balanced accuracy. Qwen2.5-VL's own vision encoder (layer 0, before the language model) reached 0.562, numerically below its layer $-8$ ($p = 0.20$), and its AUROC was significantly lower than CLIP's (0.736 vs.\ 0.799, $p = 0.008$). Within Qwen, the language-model layers may refine the visual features (not significant), peaking at intermediate depth, whereas CLIP's encoder reaches this level without a language model.

\begin{table}[t]
\centering
\caption{Frozen image encoders on the same heatmaps (+ age + valid fraction; same classifier and folds; three-class). CV: mean $\pm$ SD; LOSO: leave-one-subject-out. L: layer; SSL: self-supervised; VL: vision--language.}
\label{tab:encoders}
\footnotesize
\setlength{\tabcolsep}{2.5pt}
\begin{tabular}{llcccc}
\hline
Encoder & Pretrain. & Params & Bal.\ acc.\ CV & AUROC & LOSO \\
\hline
ResNet-50           & ImageNet  & 25M  & 0.574 $\pm$ 0.089 & 0.738 & 0.590 \\
DINOv2 ViT-B        & SSL       & 86M  & 0.557 $\pm$ 0.092 & 0.742 & 0.565 \\
CLIP ViT-L          & img--text & 304M & \textbf{0.623 $\pm$ 0.095} & \textbf{0.799} & \textbf{0.630} \\
Qwen2.5-VL (L0)     & VL        & 0.7B & 0.562 $\pm$ 0.081 & 0.736 & 0.565 \\
Qwen2.5-VL (L$-8$)  & VL        & 8.3B & 0.599 $\pm$ 0.092 & 0.760 & 0.625 \\
\hline
\end{tabular}
\end{table}
\subsection{Robustness to Shortcuts}
Table~\ref{tab:robust} probes the shortcut controls further. Adding sex, which differed between groups (Table~\ref{tab:participants}), lowered the balanced accuracy of every model (e.g., VLM 0.547, site shortcut 0.522) but left AUROC unchanged, showing that balanced-accuracy differences of this size are within the noise of the decision threshold. On AUROC, the embedding added information beyond the covariates, with linear (0.757 vs.\ 0.701, $p = 0.016$) and nonlinear age terms (0.760 vs.\ 0.709, $p = 0.008$), and beyond site: adding it to the site, age, valid-fraction, and sex model raised AUROC from 0.758 to 0.806 ($p = 0.013$, uncorrected). Site was, however, decodable from the embeddings within the TD group alone (site A vs.\ B: balanced accuracy 0.77 for Qwen2.5-VL, 0.67 for CLIP, and 0.72 for classical gaze statistics), which may reflect site differences in age range and data quality among TD children as well as recording setup; leave-one-site-out testing (Section~\ref{sec:crosssite}) is therefore the strictest evidence. The main models use only the 13 movies shown at every site, so movie identity cannot act as a site proxy; adding the site-specific and theory-of-mind movies lowered accuracy (0.558). For the binary TD versus ASD contrast, the VLM reached 0.756 (AUROC 0.812), compared with 0.737 for the site shortcut and 0.710 for gaze statistics.
\subsection{Density Control}
To test whether the result depends on how much gaze was recorded, we rendered each trial from only its first 300 valid samples as a scanpath image. With age and valid-sample fraction, these density-controlled embeddings reached 0.545, compared with 0.484 for age and valid-sample fraction alone on the same trials ($+0.061$; H3, $p = 0.20$), so the gain persists in direction when density is controlled but is not significant. The heatmap representation was less robust to this control: density-controlled heatmap embeddings alone fell to 0.489, compared with 0.553 without the control, indicating that part of the heatmap signal reflects recording density. We therefore consider the scanpath result the density-robust evidence and treat the density sensitivity of heatmaps as a limitation (Section~\ref{sec:discussion}).

\subsection{Per-Paradigm Analysis}
\label{sec:paradigms}
\begin{figure}[t]
\centering
\includegraphics[width=\columnwidth]{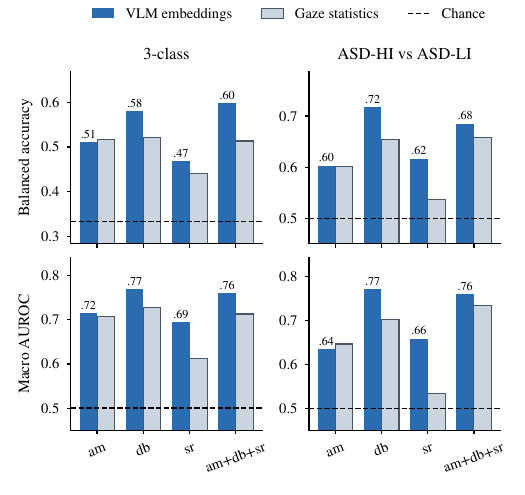}
\caption{Per-paradigm results on the 13 movies shown at all sites (child-level 5-fold CV $\times$10, mean over folds). Top: balanced accuracy; bottom: macro one-vs-rest AUROC. VLM: frozen Qwen2.5-VL heatmap embeddings + age + valid-sample fraction; gaze statistics: 46 classical features + age + valid-sample fraction. Dashed lines: chance. am: animate mechanical motion; db: dynamic biological motion; sr: social referencing.}
\label{fig:paradigms}
\end{figure}

Fig.~\ref{fig:paradigms} shows balanced accuracy and AUROC for each paradigm on the 13 movies shown at all sites.  Dynamic biological motion (db) was the best single paradigm, reaching 0.581 for the three-class problem and 0.717 (CV) / 0.773 (LOSO) for ASD-HI versus ASD-LI. Animate mechanical motion (am) and social referencing (sr) were lower, at 0.511 and 0.468 for three classes. Combining the three shared paradigms gave the best and most robust result (0.598 CV, 0.620 LOSO). Adding the theory-of-mind (tm) movies, available at only two sites, did not help (0.558 for all four paradigms). Selecting the best combination on validation folds with nested cross-validation, gave 0.564, below the score for using all three paradigms, so choosing paradigms does not improve accuracy. For three classes, the advantage of the VLM over classical gaze statistics was largest for dynamic biological motion (about $+0.06$), whereas on am the two performed equally.

\subsection{Cross-Site Generalization}
\label{sec:crosssite}
With one site held out, the three-class model reached 0.593 when tested on site A and 0.487 when tested on site B (Table~\ref{tab:main}), the weakest result in this study. The ASD-HI versus ASD-LI contrast transferred better (0.741 and 0.655). In the per-paradigm analysis (Section~\ref{sec:paradigms}), we also evaluated a binary TD versus ASD contrast, in which both autistic groups are combined; with all three shared paradigms it reached 0.784 and 0.750 on the held-out sites. Because each test set comes from a single site, these figures cannot be produced by the site shortcut. For ASD-HI versus ASD-LI, dynamic biological motion alone dropped from 0.734 on site A to 0.514 on site B, whereas combining the three paradigms was more robust (mean 0.698). The three-class limitation was shared by all inputs: tested on site B, every model, including CLIP (0.467) and gaze statistics (0.463), stayed at the level of age and valid-sample fraction (0.465), whereas on site A CLIP reached 0.625.
\subsection{What the Predictions Track}
\label{sec:track}
Within the 66 autistic children, the model's probability of ASD-LI decreased with full-scale IQ (Spearman $\rho = -0.53$, $p < 0.001$; $\rho = -0.40$, $p = 0.0008$ after partialling out age and valid-sample fraction), and dwell in the most-viewed regions increased with it ($\rho = 0.43$; partial $\rho = 0.26$, $p = 0.036$). Because full-scale IQ, age, and valid-sample fraction are themselves correlated, and several ASD-LI children fall outside the range in which such adjustments are well supported, we treat the raw correlations as primary and the partial correlations as a check that the association is not explained by age or data quality alone. Across all children with an FSIQ score, dwell in the core correlated with FSIQ at $\rho = 0.49$. The largest step in the dwell gradient lies between the two IQ groups (0.76 vs.\ 0.65), not between TD and ASD-HI (0.79 vs.\ 0.76), and ASD-HI, whose FSIQ lies in the average range but below that of TD (97.9 vs. 115.2), was the hardest to recognize (42\% recall).

\subsection{Negative Results and Explainability}
Prompting the VLM directly was at chance (zero-shot 0.333, one-shot 0.356), and adding caption embeddings did not improve on the image embedding (0.603 vs.\ 0.599).

\begin{figure}[t]
\centering
\includegraphics[width=\columnwidth]{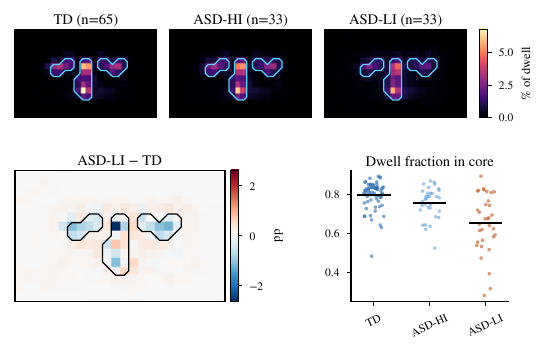}
\caption{True dwell on the $24{\times}15$ screen grid (13 shared movies). Top: mean dwell per group on a shared scale; outline: core region (top 10\% of cells in the map pooled over all children). Bottom left: ASD-LI minus TD (percentage points); the deficit lies inside the core. Bottom right: per-child fraction of dwell in the core (group means 0.79, 0.76, and 0.65 for TD, ASD-HI, and ASD-LI).}
\label{fig:dwell}
\end{figure}

The token attributions were faithful to the classifier's read-out. Removing the 30\% of gaze cells with the highest attribution lowered the predicted probability of the true class by 0.081, about twice the drop for removing the same number of random gaze cells   (0.039; Wilcoxon test on per-child means, $n = 131$, $p < 10^{-13}$), so the attributed cells drive the model's decisions. Children's actual dwell showed a graded pattern (Fig.~\ref{fig:dwell}): the fraction of dwell in the most-viewed regions (core) was 0.79 for TD, 0.76 for ASD-HI, and 0.65 for ASD-LI. After adjusting for valid-sample fraction, age, and site, the group effect remained significant ($p = 0.0001$; ASD-HI $-0.044$ vs.\ TD, $p = 0.026$; ASD-LI $-0.100$ vs.\ TD, $p < 0.001$). Defining the core with equal weight per group gave the same 36 cells and the same result ($p = 0.00014$). The ASD-LI deficit lay inside the core, with the remaining dwell spread thinly across the screen, indicating less concentrated gaze rather than a shift to other regions. The same pattern held for macro AUROC (Fig.~\ref{fig:paradigms}, bottom): dynamic biological motion was the strongest single paradigm (0.77 for both tasks), and the VLM matched or exceeded gaze statistics on every paradigm, with the largest margin on social referencing.

\section{Discussion}
\label{sec:discussion}
A frozen, off-the-shelf vision-language model with no fine-tuning and only a linear probe can extract gaze features that separate TD, ASD-HI, and ASD-LI children above chance at the child level and numerically exceed conventional gaze statistics and baseline models on balanced accuracy within site, although not significantly after correction with 131 children. Two complementary analyses indicate that this signal reflects how concentrated gaze is: after adjusting for valid-sample fraction, age, and site, the fraction of dwell in the most-viewed regions differs across groups, and the deletion test confirms that the model relies on the gaze cells it attributes. The information is concentrated in dynamic biological motion, especially for separating ASD-HI from ASD-LI, consistent with the well-documented reduction in attention to human motion and to characters' eyes in ASD across the full age range \cite{Vinçon-Leite2026Global}. ASD-HI is the hardest group because it sits between TD and ASD-LI on every dwell measure and closer to TD, which explains the model's main confusion: 36\% of ASD-HI children were predicted as TD (Table~\ref{tab:confusion}). This graded rather than categorical structure is consistent with evidence that gaze behavior shows substantial inter-individual variability with continuous, normally distributed patterns \cite{Vinçon-Leite2026Global}.

The representation appears to track the developmental maturity of gaze, graded by cognitive level, more than diagnosis per se. Predictions and dwell concentration correlated with full-scale IQ within the autistic group, the largest dwell difference separated the two IQ groups rather than TD from ASD-HI, and ASD-HI children, whose FSIQ is in the average range though lower than TD, were most often classified as TD. This is consistent with eye-tracking work in which children with developmental delay fall between TD and autistic children on social attention~\cite{klin2009two,frazier2021social}. We used a cut-point of 85, one standard deviation below the population mean, rather than the intellectual-disability threshold of 70, to obtain two equally sized autistic groups (33 each); as a result, ASD-LI spans a wide range (FSIQ 20--83), which the continuous FSIQ analysis (Section~\ref{sec:track}) avoids. Future work should model FSIQ as a continuous target and include a developmental-delay comparison group.

Our accuracies are lower than the 95.6\% reported by BioMotion-VL~\cite{petrov2026biomotionvl}, but the two settings differ in ways that make the numbers not directly comparable. BioMotion-VL addressed binary TD versus ASD classification within a single biological-motion paradigm and reported fold-averaged accuracy, whereas the present task separates three groups, including two subgroups defined by intellectual functioning, and is evaluated with balanced accuracy, child-level splits, leave-one-site-out testing, and naive baselines. These baselines matter in multi-site gaze data: recording site, age, and data quality alone reached 0.55 balanced accuracy on our three-class task, largely because the proportion of autistic children differed between sites; such a baseline reflects recruitment rather than any property of gaze, but it shows how much accuracy a model can obtain without using gaze at all. We therefore recommend that gaze-based classification results be reported alongside such baselines. 

Prompting was at chance and captions added nothing, unlike in BioMotion-VL~\cite{petrov2026biomotionvl}, where statistical captions helped, so the useful part of a VLM for gaze is its visual representation. In the exploratory encoder comparison, CLIP performed comparably to the 7B VLM and ImageNet and self-supervised encoders were weaker, but the encoders also differ in size, training data, and input resolution, so this comparison cannot isolate the effect of language alignment.

With 131 children and 33 per ASD group, confidence intervals are wide and the corrected resampled $t$-test has limited power: only differences of about 0.13--0.15 balanced accuracy were detectable with 80\% power, and detecting the observed H2 difference (0.05) would require roughly 1{,}200 children. The comparisons for the 7B VLM were consistent in direction but not significant after Holm correction, and the gains of the CLIP encoder come from an exploratory comparison that should be confirmed on new data. Three-class transfer to site B stayed at the level of age and valid-sample fraction for every encoder, and site C contributed a single child. Because group composition differed by site, site-aware baselines and site-decoding results mainly reflect recruitment and should not be read as effects of the recording setup. More generally, FSIQ, age, sex, and data quality are entangled across groups, and no analysis here fully separates their effects. Heatmap embeddings were partly sensitive to the amount of recorded gaze, whereas density-controlled scanpath images retained their gain in direction. The reported layer and pooling choices were made on the same cross-validation results, and macro AUROC did not separate the VLM from the site-based shortcut. Finally, the models see only gaze, not the movie frames; combining gaze with stimulus content, adding sites, and lightweight fine-tuning are natural next steps.

\section{Conclusion}
We represented gaze trials as heatmap images, embedded them with a frozen Qwen2.5-VL-7B, and classified them into TD, ASD-HI, and ASD-LI using a lightweight linear classifier. Under child-level evaluation with naive baselines, the pipeline reached 0.60 three-class balanced accuracy (chance 0.33), numerically above classical gaze statistics and a site-based shortcut, and in an exploratory comparison a frozen CLIP image encoder performed comparably at a fraction of the model size. Dynamic biological motion was the most informative paradigm, and both attributions and true dwell showed gaze concentration on the most-viewed regions graded across groups (TD $>$ ASD-HI $>$ ASD-LI). Three-class generalization to a new site remains limited, and because group composition differs by site and age, these models are not ready for practical use.

Future work should model FSIQ as a continuous target, add sites, and test whether combining gaze with the stimulus frames improves cross-site generalization.
\section*{Acknowledgment}
This work was funded by K01~MH104739, SFARI~\#383661, and P50~HD103524.
\bibliographystyle{IEEEtran}
\bibliography{sections/ref}
\end{document}